\documentclass[10pt,twocolumn,letterpaper]{article}

\usepackage[pagenumbers]{cvpr} %

\usepackage{pifont}
\newcommand{\cmark}{\ding{51}}  %
\newcommand{\xmark}{\ding{55}}  %

\usepackage{booktabs}

\usepackage{acro}

\DeclareAcronym{aj3d}{
  short = AJ,
  long  = 3D Average Jaccard,
}

\DeclareAcronym{tap}{
  short = TAP,
  long  = Track Any Point,
}

\DeclareAcronym{waso}{
  short = WASO,
  long  = World Anchored Scale Optimization,
}

\AtEndPreamble{%
  \crefname{supsection}{App.}{Apps.}%
  \Crefname{supsection}{App.}{Apps.}%
}

\definecolor{cvprblue}{rgb}{0.21,0.49,0.74}
\usepackage[pagebackref,breaklinks,colorlinks,allcolors=cvprblue]{hyperref}

\title{What Does It Cost to Go Online? \\ Depth-Scale Consistency in Causal 3D Point Tracking}
\author{Leonard Kl\"upfel$^{1}$ \quad Sebastian Jung$^{1}$ \quad Wout Boerdijk$^{1}$\\
Rudolph Triebel$^{1,2}$ \quad Maximilian Durner$^{1}$\\[0.4em]
$^{1}$German Aerospace Center (DLR) \qquad $^{2}$Karlsruhe Institute of Technology\\
{\small \{leonard.kluepfel, sebastian.jung, wout.boerdijk, rudolph.triebel, maximilian.durner\}@dlr.de}
}

\begin{document}
\twocolumn[{%
\renewcommand\twocolumn[1][]{#1}%
\maketitle
\begin{center}
  \centering
  \includegraphics[width=\linewidth]{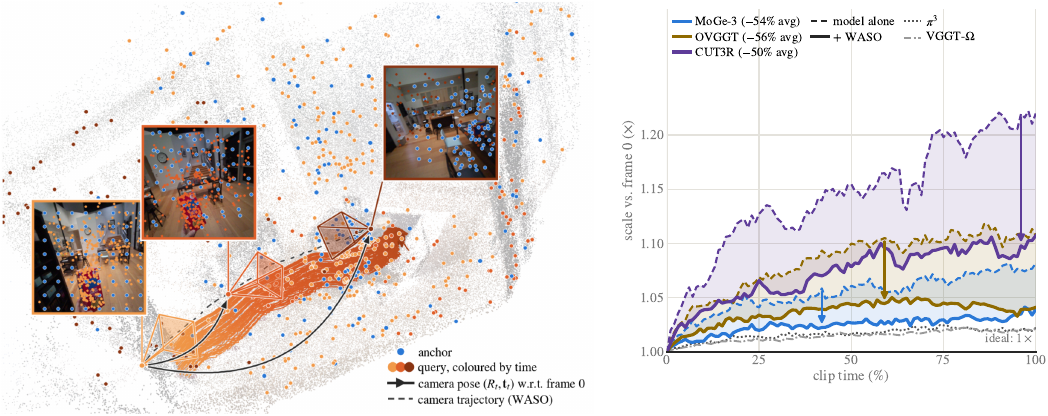}
  \captionof{figure}{\textbf{Online 3D point tracking with WASO.}
  Left: our scale-consistent WASO approach (Track-On-R with MoGe-3 depth) causally tracking static anchors (blue) and query points, shown alongside the estimated camera poses. Query trajectories are colored by clip time, with motion trails highlighting the dynamic object. 
  Right: per-frame depth scale relative to frame $0$ on static points, on TAPVid-3D minival.}
  \label{fig:teaser}
\end{center}
\vspace{1em}
}]
\begin{abstract}
While recent years have shown the emergence of strong, offline 3D Tracking-Any-Point (TAP) methods, real-world applications such as robotics require causal, online estimation.
Currently, the literature lacks a proper analysis of online 3D TAP performance. 
To close this gap, we perform a detailed evaluation to answer what it costs to track in 3D strictly online, using only frames up to the current one.
Lifting an online 2D tracker with a monocular depth model serves as a natural causal baseline, and our oracle analysis on TAPVid-3D reveals that its error is dominated by depth. 
Specifically, we decompose depth error into a per-frame scale that drifts over the clip across all tested online depth models while remaining constant for offline ones.
To resolve this, we propose a training-free, model-agnostic approach: World Anchored Scale Optimization (WASO). 
WASO tracks a sparse grid of anchor points alongside queries, registers them causally against a static map via PnP with RANSAC, and computes the median log-ratio between map and predicted depths to rescale each new frame. %
WASO raises the lifted baseline by up to 6 AJ points on TAPVid-3D minival, making a fully online system competitive with the best offline methods on both minival and full splits.
Because it operates purely on scale, our registration also enhances video-depth consistency and camera pose estimation for the underlying depth models.
Project page: \href{https://letchke.github.io/waso/}{this https URL}.
\end{abstract}
\section{Introduction}
\label{sec:intro}
Robots perceive their environment through a continuous stream of visual observations, from which they must infer changes in the surrounding world to interact with it effectively.
Point tracking~\cite{doersch_tap-vid_2023,koppula_tapvid-3d_2024} provides a fundamental means of understanding visual motion by following points across consecutive frames.
However, conventional 2D point tracking is limited to the image plane, whereas robots require 3D tracking to reason about the spatial structure and motion of their physical environment.
Furthermore, robotic applications depend on causal processing of visual observations, without access to future frames.
While existing 3D point trackers achieve strong results, they operate offline and require the full video, whereas current online trackers are restricted to 2D.
Our goal is therefore to enable \textit{online 3D point tracking}.

A natural approach to online 3D point tracking is to build on two individually strong components: (i) online 2D trackers, which perform on par with their offline counterparts~\cite{zholus_tapnext_2025,aydemir_track-on_2025}, and (ii) pre-trained foundation models for monocular geometry estimation~\cite{wang_3_2025,lu_2026_ovggt,kong_moge-3_2026}.
Crucially, this na\"ive direct lifting falls substantially below leading offline 3D point tracking methods~\cite{jain_trackeverything_2026,fradlin_arrow_2026}.
This raises the question: \textit{Where does this performance gap originate, and how can it be closed?}

We answer this by conducting an oracle analysis, replacing individual components of the lifting pipeline with ground-truth information.
Our analysis shows that perfect 2D tracks yield only marginal improvements, proving that depth estimation is the dominant source of error.
More specifically, we find that streaming-based depth models accumulate scale drift over time, whereas single-frame depth models predict depth independently and thus lack a consistent scale across frames.
Both effects introduce inter-frame scale inconsistencies that prevent coherent reconstruction of 3D motion over time (see \cref{fig:teaser} and \cref{fig:problem}).

To address this issue, we propose \textit{\acf{waso}}, a training-free method that aligns incoming depth predictions to a shared reference depth scale.
\ac{waso} tracks a sparse grid of anchor points alongside the query points and uses their correspondences across frames to estimate the relative scale of each new depth prediction.
This enables temporally consistent 3D reconstruction in a causal setting, without requiring future observations or additional training.

Our \ac{waso}-enhanced modular approach establishes online 3D point tracking as a viable alternative to offline methods, achieving competitive performance without access to future frames. %
The experiments demonstrate that across diverse combinations of online 2D trackers and monocular depth models, incorporating \ac{waso} consistently improves 3D tracking performance.
Gains are most pronounced for single-frame depth models, while we show that streaming-based models can also benefit from correcting accumulated scale drift.

To conclude, we contribute the following:
\begin{itemize}
\item \textbf{Locating the Online Gap.} We conduct an oracle analysis revealing that overall error is dominated by depth quality, whereas transitioning from offline to causal online primarily introduces per-frame scale inconsistencies.%
\item \textbf{Establish Online Benchmark.} We introduce an evaluation protocol for online 3D point tracking and provide a strong baseline to facilitate future research in this setting. %
\item \textbf{Online 3D Point Tracking.} We present the first strong online, streaming 3D point tracking approach that achieves performance competitive with offline methods. At its core is \ac{waso}, a causal depth-scale alignment method that can be combined with different online 2D trackers and monocular depth models.
\item \textbf{Beyond Tracking.} We demonstrate the utility and applicability of our approach to related downstream tasks, namely video depth and camera pose estimation.
\end{itemize}

\section{Related Work}
\label{sec:related_work}

\noindent\textbf{2D Point Tracking.} In the TAP-Vid~\cite{doersch_tap-vid_2023} task, trackers typically process time bidirectionally, either sequence-wide~\cite{doersch_2023_tapir,doersch_2024_bootstap}, within sliding windows~\cite{karaev_cotracker3_2024} or online, frame by frame~\cite{aydemir_track-on_2025,zholus_tapnext_2025}. %
Currently, two primary paradigms exist for frame-by-frame online tracking.
TAPNext~\cite{zholus_tapnext_2025,jung_2026_CVPR} deploys causal masked token decoding that interleaves temporal recurrence with spatial attention. %
Crucially, TAPNext requires the total number of query points upfront: non-visible points are initialized with a learnable dummy token and updated once they first become visible.
Track-On models~\cite{aydemir_track-on_2025,aydemir_track-on2_2025,aydemir_2026_trackonr} initialize each query from its initial frame, propagate it through a memory of past frames, and match it coarse-to-fine against the current frame. %
We build upon these online 2D trackers.

\noindent\textbf{Offline 3D Point Tracking.} While recent work has introduced online 2D point trackers, 3D point tracking~\cite{koppula_tapvid-3d_2024} remains strictly limited to offline methods.
Dedicated 3D trackers vary by representation, utilizing explicit 3D point clouds~\cite{jain_trackeverything_2026,zhang_tapip3d_2025,xiao_spatialtrackerv2_2025} or query-based latent scene representations~\cite{zhang_efficiently_2025,fradlin_arrow_2026}.
Methods also differ in input: some rely on external depth maps or pointmaps~\cite{zhang_tapip3d_2025,ngo_delta_2024,jain_trackeverything_2026}, whereas others operate strictly on RGB.
Among RGB-only methods, most leverage pre-trained geometry models~\cite{xiao_spatialtrackerv2_2025, fradlin_arrow_2026, st4rtrack2025, huang_2026_CVPR, badki_l4p_2025}. %
Furthermore, all methods process the entire video either as the full sequence~\cite{zhang_efficiently_2025, fradlin_arrow_2026,xiao_spatialtrackerv2_2025,huang_2026_CVPR} or within sliding windows~\cite{zhang_tapip3d_2025,jain_trackeverything_2026,badki_l4p_2025}.
Seurat~\cite{cho_seurat_2025} also relies on off-the-shelf 2D tracks but uses a transformer to estimate per-track depth variations within 8-frame windows and anchors them to monocular depth predictions via median matching over entire video clips.
We share the intuition that 2D tracks carry strong depth cues.
However, Seurat evaluates under per-trajectory depth alignment, a less strict~\cite{koppula_tapvid-3d_2024} and less realistic metric for our causal setting. %
We highlight that all prior TAP methods are either online but in 2D or offline in 3D, by design or by relying on offline depth priors, and no prior work addresses the 3D online realm.  

\noindent\textbf{Geometric Foundation Models.} Geometric Foundation Models (GFMs)~\cite{wang_3_2025,wang_2026_CVPR} process all frames offline and jointly by alternating frame-wise and global attention, enabling geometrically consistent predictions across an entire sequence.
Streaming models make this causal: CUT3R~\cite{wang_cut3r_2025} maintains a recurrent state whose update is reinterpreted by TTT3R~\cite{chen_2025_ttt3r} as test-time training; StreamVGGT~\cite{dohng_2025_streamVGGT} uses causal attention with a key-value cache, which OVGGT~\cite{lu_2026_ovggt} bounds; LingBot-Map~\cite{chen_2026_geometric} maintains a structured memory of past frames; and FlashDepth~\cite{chou_2025_flashdepth} integrates a Mamba~\cite{tri_mamba2_2024} module into Depth Anything V2~\cite{yang_2024_depth}.
However, as acknowledged by CUT3R, online methods may drift over very long sequences in the absence of global alignment~\cite{wang_cut3r_2025}.
Single-image models like MoGe~\cite{kong_moge-3_2026,wang_moge-2_2025} and Depth Anything~\cite{yang_2024_depth,lin_depthanything3_2025} predict accurate per-frame geometry, but lack cross-frame scale consistency by design.

\noindent\textbf{Scale Consistency and Monocular Visual Odometry.} Classical structure-from-motion (SfM) and multi-view stereo (MVS)~\cite{schoenberger_2016_sfm,schoenberger2016mvs} recover camera poses and static geometry via multi-view triangulation and bundle adjustment, requiring camera parallax and failing on dynamic content. 
While modern monocular SLAM and visual odometry integrate learned priors~\cite{maggio_2025_vggt-slam,teed_2021_droid,murai2024_mast3rslam} to improve robustness, temporal scale drift remains a persistent bottleneck. 
Closer to our setup, pseudo-RGB-D SLAM methods~\cite{tateno_2017_cnnslam,tiwari_2020_pseudo,zhang_2024_glorie,lipson_2024_deep} register incoming frames against a map built from predicted depth, but treat that depth as scale-consistent and optimize solely for camera pose, leaving per-frame depth drift unaddressed. 
Similarly, test-time optimization~\cite{luo_consistent_2020,kopf_robust_2021} and video depth models~\cite{hu_2025_depthCrafter} enforce temporal consistency, but typically rely on heavy optimization or offline processing. 
Conceptually, we share the idea of registering frames against a sparse 3D map via 2D-3D PnP, but inverting its purpose: rather than building a globally consistent SLAM map, we use pose-only registration to isolate and correct per-frame depth scale, enabling strict causality and robust generalization to dynamic 3D point tracking without fine-tuning.

Overall, to the best of our knowledge, no existing method combines online, causal 3D point tracking with temporally consistent depth scales.
\section{Enabling Online 3D Point Tracking}
\label{sec:method}

\begin{figure}[t]
  \centering
  \includegraphics[width=\linewidth]{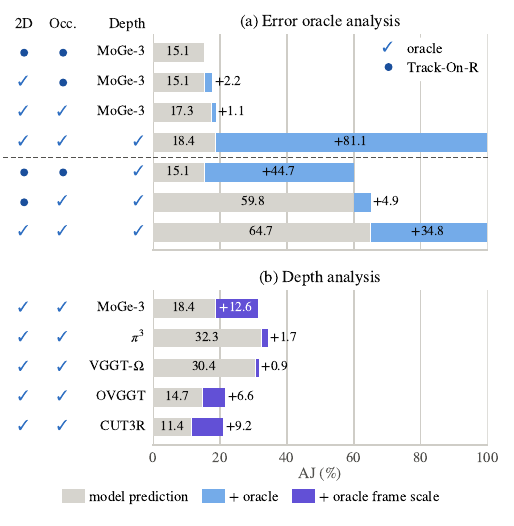}
  \caption{\textbf{Tracking Online in 3D Analysis.} Evaluated on TAPVid-3D minival using the standard protocol. %
  (a) \emph{Error oracle analysis}: systematically replacing estimated components (grey) of Track-On-R (black dots) and MoGe-3 with oracle signals (blue ticks) reveals that depth estimation is the primary bottleneck.
  (b) \emph{Depth error decomposition}: evaluating models under predicted depth, aligned by the oracle frame scale (purple, \cref{eq:scale}).
  This affects online and streaming models the most and offline approaches, which have access to the full video, the least.
  }
  \label{fig:problem}
\end{figure}

We assume a stream of RGB frames $I_0, I_1, \ldots$ with known intrinsics $K$, and a set of query points $q_n = (t_n, \mathbf{u}_n)$ for $n = 1, \ldots, N$, where each query specifies a target point at pixel coordinates $\mathbf{u}_n \in \mathbb{R}^2$ starting from its appearance frame $t_n$.
For every frame at $t \ge t_n$, our goal is to output the 3D position $\mathbf{X}^n_t$ in the camera frame at $t$ and its binary visibility, using only frames up to $t$. %
Outputs emitted for frame at $t$ are final and never revised.

As, to the best of our knowledge, no end-to-end learning online 3D point trackers exist, a natural baseline is to lift causal 2D tracks using single-frame or streaming depth models.
Specifically, a causal 2D tracker predicts the image position $\hat{\mathbf{x}}^n_t$ of each query starting from $\hat{\mathbf{x}}^n_{t_n} = \mathbf{u}_n$ along with its visibility, while a depth model estimates a depth map $D_t$ per frame.
Each point is lifted into the camera frame of $t$ via back-projection:
\begin{equation}
  \hat{\mathbf{X}}^n_t = \hat z^n_t\, K^{-1} \tilde{\mathbf{x}}^n_t,
  \label{eq:lift}
\end{equation}
where $\hat z^n_t = D_t(\hat{\mathbf{x}}^n_t)$ is the predicted depth value and $\tilde{\mathbf{x}}^n_t = (\hat{\mathbf{x}}^{n\top}_t, 1)^\top$ are homogeneous pixel coordinates.
In the following, we analyze the performance and error characteristics of this pipeline and propose a training-free approach that enables competitive 3D online point tracking.

\subsection{Identifying the Cost of Going Online}
\label{sec:problem}
\begin{figure*}[t]
  \centering
  \includegraphics[width=\linewidth]{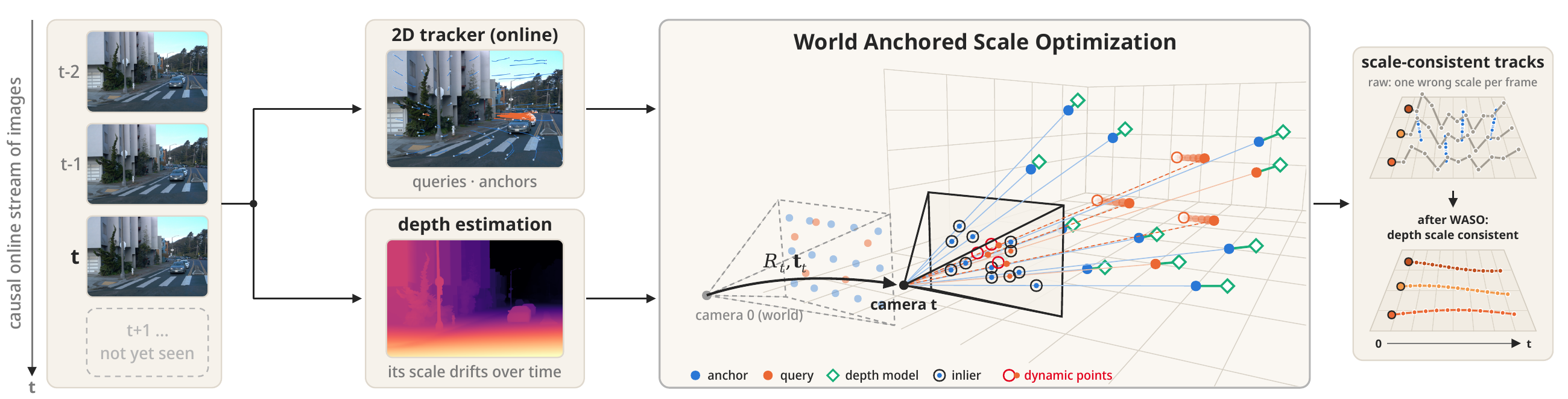}
  \caption{\textbf{Pipeline Overview.}
  Given $K$, a 2D tracker, and a depth model, we track points causally in 3D.
  Lifted query tracks are aligned to a consistent world frame using \textit{World Anchored Scale Optimization (WASO)}, which registers each frame against a map of static points to read off the scale correction.
  The world map is defined by the camera of the first frame and populated with a grid of anchor points (blue) alongside queries (orange).
  Camera poses are estimated via PnP and RANSAC between 2D tracks and world points, with dynamic outliers (red) discarded.
  Comparing map depths with predicted depths (green) yields the frame scale, applied to all queries in that frame.}
  \label{fig:waso}
\end{figure*}
To understand the sources of error in online 3D point tracking, we examine the causal lifting baseline starting with Track-On-R~\cite{aydemir_2026_trackonr} paired with MoGe-3~\cite{kong_moge-3_2026}.
We systematically replace estimated components with ground-truth oracle signals or alternative predictions.
\Cref{fig:problem}(a) reports the resulting \ac{aj3d} on TAPVid-3D~\cite{koppula_tapvid-3d_2024} minival under the standard protocol.
Starting from the baseline, introducing oracle 2D tracks followed by ground-truth occlusion yields only marginal improvements.
In contrast, additionally replacing predicted depth with oracle values yields a gain of $81.1$ percentage points, reaching the theoretical performance limit.\footnote{\label{fn:ceiling}The mean limit over the subsets is $99.5$, not $100$, due to DriveTrack, which labels $0.3\,\%$ of its points visible while they project out of the image.}
Reversing this order (\cref{fig:problem}(a), bottom) confirms that depth errors exert the largest impact, followed by 2D tracking inaccuracies, while occlusion labels contribute the least.
These findings identify depth estimation as the primary bottleneck for online 3D tracking.

In \cref{fig:problem}(b), we replace oracle depth with predictions from single-frame, streaming, and offline GFMs while retaining oracle 2D tracks and occlusion values.
A wide performance gap to oracle depth persists across all methods, though it is less pronounced for offline GFMs like $\pi^3$~\cite{wang_3_2025} and VGGT-$\Omega$~\cite{wang_vggt-omega_2026}, which leverage the full video and serve as upper performance bounds.

To further analyze the influence of different depth error components, we decompose the error into global per-frame and per-track residual terms. For every track $n$ visible in the ground truth of frame $t$ (static or moving) with ground-truth depth $z^n_t$, we factor the predicted depth into a frame-wide scale and a per-track residual:
\begin{equation}
  \hat z^n_t = z^n_t\; e^{S_t}\; e^{\eta^n_t},
  \label{eq:depth}
\end{equation}
where the \emph{frame scale} $S_t$ is shared across all tracks in frame $t$, and the residual $\eta^n_t$ captures track-specific error.
We define $S_t$ as the median log depth error $r^n_t$ across the frame's static tracks:
\begin{equation}
  S_t = \operatorname*{median}_{n \in \mathcal{V}_t} r^n_t, \qquad r^n_t = \log \frac{\hat z^n_t}{z^n_t},
  \label{eq:scale}
\end{equation}
where $\mathcal{V}_t$ denotes visible ground-truth static tracks.
A track is classified as static if its ground-truth motion stays below $2\,\%$ of its depth within a $\pm 5$ frame window (see \cref{sec:supp_impl}).
Subtracting $S_t$ centers the static remainders at zero ($\operatorname*{median}_{n \in \mathcal{V}_t} \eta^n_t = 0$), isolating point-wise errors, local shape inaccuracies, and depth offsets of moving objects.

Applying this \emph{oracle frame scale} $S_t$, based on static world points, to remove inter-frame scale variation reveals its impact in \cref{fig:problem}(b): offline models $\pi^3$ and VGGT-$\Omega$ improve by only $1.7$ and $0.9$ points, respectively.
We hypothesize that because these offline models process all frames jointly they are capable of maintaining global scale consistency.
In contrast, causal streaming models (OVGGT~\cite{lu_2026_ovggt}, CUT3R~\cite{wang_cut3r_2025}) gain $6.6$ and $9.2$ points, and single-frame MoGe-3 gains $12.6$ points, competitive to offline variants.

Per-frame scale drift thus constitutes the cost of causal online and single-frame processing, as these models determine each frame's scale without access to future ones.
Even after removing the frame scale, a substantial gap to oracle depth remains in \cref{fig:problem}(b) due to the residual spread $\eta$, which shrinks only with improved depth models.
Conversely, scale drift is optimizable as a fast post-processing step, rendering it viable to address in a training-free manner which we present next.

\subsection{Closing the Online Gap: WASO}
\label{sec:waso}
To counteract progressive inter-frame scale drift without future frames, we propose \acs{waso}, a training-free, tracker- and depth-agnostic approach that causally corrects depth-scale inconsistencies as displayed in \cref{fig:waso}.
Inspired by feed-forward 3D reconstruction~\cite{wang_dust3r_2024, wang_vggt_2025, wang_vggt-omega_2026}, we define the world frame by the camera of the first frame and use its depth $D_0$ as the reference ($\hat{S}_0 = 0$).
Each subsequent depth map is aligned via a scalar log-scale correction $\hat{S}_t$, applying $D_t e^{-\hat{S}_t}$.
Here, $\hat{S}_t$ estimates the relative frame scale $S_t - S_0$ without ground truth.

Building on our findings that static world points carry the frame scale, WASO causally constructs a static point map in the world frame.
Rather than performing costly bundle adjustment or triangulation, WASO extracts geometry directly from the depth model, using a single PnP per frame against the world map to estimate $\hat{S}_t$ which also yields camera poses as a byproduct.
Background static points determine $\hat{S}_t$, while moving objects are rejected as outliers, ensuring the scale correction applies robustly across all tracks.

The map combines query tracks and a sparse grid of auxiliary \emph{anchors} re-seeded over time to maintain coverage.
Each point enters the map at the frame it is first tracked and contributes only when reported visible by the tracker.
At the initial frame at $t = 0$, with reference scale $\hat{S}_0 = 0$, visible points initialize the world map at $\mathbf{W}^{j}_{0} = \hat{\mathbf{X}}^j_0$.
We process subsequent frames $t > 0$ sequentially as follows: %

\noindent\textbf{1. Register.} We estimate the camera pose ($R_t, \mathbf{t}_t$) via PnP~\cite{lepetit_2009_EPnP,hartley_2004_multiple} with RANSAC~\cite{fischler_1981_ransac} between map points $\mathbf{W}^{j}_{t-1}$ and their 2D tracks $\hat{\mathbf{x}}^j_t$.
  An inlier satisfies the reprojection error threshold:
  \begin{equation}
    e^j_t = \big\| \pi\big( K (R_t \mathbf{W}^{j}_{t-1} + \mathbf{t}_t) \big) - \hat{\mathbf{x}}^j_t \big\| < \tau_{\mathrm{proj}},
    \label{eq:reproj}
  \end{equation}
  with $\pi(\mathbf{y}) = (y_1 / y_3,\, y_2 / y_3)^\top$.
  Starting from the previous pose, the hypothesis with the most inliers is refined using Levenberg--Marquardt~\cite{levenberg_1944_method,marquardt_1963_algorithm} with a fixed map.

\noindent\textbf{2. Scale.} Letting $[R_t \mathbf{W}^{j}_{t-1} + \mathbf{t}_t]_z$ be the z-component of the world map point $j$ in camera $t$, we estimate the scale over the inliers $\mathcal{I}_t$:
  \begin{equation}
    \hat S_t = \operatorname*{median}_{j \in \mathcal{I}_t} \log \frac{\hat z^j_t}{[R_t \mathbf{W}^{j}_{t-1} + \mathbf{t}_t]_z}.
    \label{eq:waso_scale}
  \end{equation}

\noindent\textbf{3. Update.} Each inlier's corrected position $e^{-\hat S_t}\hat{\mathbf{X}}^j_t$ is transformed into the world frame and integrated into the map via a cumulative mean over its $c_j$ observations:
  \begin{equation}
    \mathbf{W}^{j}_{t} = \frac{c_j \mathbf{W}^{j}_{t-1} + R_t^\top \big( e^{-\hat S_t}\hat{\mathbf{X}}^j_t - \mathbf{t}_t \big)}{c_j + 1}, \qquad c_j \leftarrow c_j + 1.
    \label{eq:waso_update}
  \end{equation}
\noindent\textbf{4. Grow.} Newly tracked points, i.e., new queries and anchors re-seeded periodically or when too few remain visible, are lifted at the estimated scale $e^{-\hat S_t}\hat{\mathbf{X}}^j_t$, transformed into the world frame using $(R_t, \mathbf{t}_t)$ as in Step~3.
Points that appear frequently but rarely register as inliers are pruned to remove moving objects.
If too few inliers register, the system keeps the previous scale ($\hat S_t = \hat S_{t-1}$) and estimates the pose by frame-to-frame PnP instead.
Finally, corrected depths $D_t\, e^{-\hat S_t}$ scale all queries in frame $t$, outputting $e^{-\hat S_t}\hat{\mathbf{X}}^n_t$.

Additionally, WASO filters points with unreliable depth histories.
Defining $\ell^n_t = \log \hat z^n_t - \hat S_t$ as the corrected log depth of query $n$ and $t'' < t' < t$ its preceding two visible frames, we evaluate depth stability causally via:
\begin{equation}
  a^n_t = \big| \ell^n_t - 2\, \ell^n_{t'} + \ell^n_{t''} \big|,
  \label{eq:abstain}
\end{equation}
marking the point as occluded whenever $a^n_t$ exceeds a threshold $\tau_a$.
Here, $a^n_t$ represents the discrete second derivative of log depth over time.
While a first difference flags genuine depth changes (such as ego-motion), the second derivative remains zero under smooth linear trends and spikes only during abrupt reversals.
This training-free filter integrates seamlessly with any tracker and depth model.

\section{Experiments}
\label{sec:exp}
We evaluate causal streaming under two paradigms (\cref{sec:tapvid3d}): a standard and a new online protocol.
Following ablations (\cref{sec:ablation}), we demonstrate broader utility (\cref{sec:vdepth}) on video depth and camera pose estimation.

\begin{figure}[t]
\centering
\includegraphics[width=\linewidth]{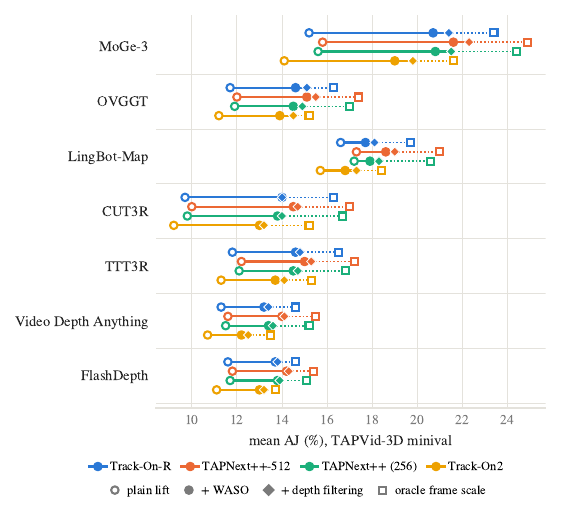}
\caption{\textbf{WASO-enhanced Online 2D Tracker $\times$ Depth Model.} Evaluated on TAPVid-3D minival, standard protocol with both passes causal, and reporting mean AJ.
 Starting from the plain lift (\emph{open circle}) with known $K$, WASO (\emph{dot}) substantially improves AJ across trackers and depth models, and depth filtering (\emph{diamond}) boosts it further.
 The \emph{open square} is the oracle frame scale (\cref{eq:scale}) on the same tracker's 2D tracks and occlusion: the upper bound of perfect per-frame scale. }
\label{fig:grid}
\end{figure}
\subsection{Implementation Details}
\label{sec:impl}
Following the official TAPVid-3D protocol, predictions are evaluated at $256 \times 256$ resolution.
WASO operates directly within this $256 \times 256$ raster by rescaling both tracks and camera intrinsics accordingly, ensuring that pixel-space thresholds remain consistent across all datasets.
We seed an $8 \times 8$ grid of anchors at frame $0$ and every $32$ frames thereafter, triggering additional re-seeding whenever fewer than $32$ prior anchors remain visible.
Details are in \cref{sec:supp_impl}. %

\subsection{Evaluation Datasets and Metrics}
\label{sec:eval_met}
We evaluate on all subsets of TAPVid-3D~\cite{koppula_tapvid-3d_2024}, Aria Digital Twin (ADT), DriveTrack, and Panoptic Studio (PStudio), across both the \textit{minival} and \textit{full} splits.
As our key metrics, we report \textit{3D Average Jaccard} (AJ), \textit{Average Percent of points within Distance} (APD), and \textit{Occlusion Accuracy} (OA)~\cite{koppula_tapvid-3d_2024}, where higher values indicate better performance.

\begin{table*}[t]
\centering
\scriptsize
\setlength{\tabcolsep}{2pt}
\caption{\textbf{WASO-enhanced 3D point tracking} across 2D trackers and depth models on TAPVid-3D (\emph{minival / full split}).
Online protocol scores every track, queried at its first visible frame and from there on, forward only, so no frame before the query enters the scoring or the median scaling.
AJ, APD and OA (\%) per subset and averaged.
Bold / underlined: best / second-best value per column.}
\label{tab:online_protocol}
\resizebox{\textwidth}{!}{%
\begin{tabular}{llr@{\,}l r@{\,}l r@{\,}l r@{\,}l r@{\,}l r@{\,}l r@{\,}l r@{\,}l r@{\,}l r@{\,}l r@{\,}l r@{\,}l}
\toprule
\multicolumn{2}{l}{} & \multicolumn{6}{c}{DriveTrack} & \multicolumn{6}{c}{ADT} & \multicolumn{6}{c}{Panoptic Studio} & \multicolumn{6}{c}{Average} \\
\cmidrule(lr){3-8} \cmidrule(lr){9-14} \cmidrule(lr){15-20} \cmidrule(lr){21-26}
Depth model & 2D tracker & \multicolumn{2}{c}{AJ$\uparrow$} & \multicolumn{2}{c}{APD$\uparrow$} & \multicolumn{2}{c}{OA$\uparrow$} & \multicolumn{2}{c}{AJ$\uparrow$} & \multicolumn{2}{c}{APD$\uparrow$} & \multicolumn{2}{c}{OA$\uparrow$} & \multicolumn{2}{c}{AJ$\uparrow$} & \multicolumn{2}{c}{APD$\uparrow$} & \multicolumn{2}{c}{OA$\uparrow$} & \multicolumn{2}{c}{AJ$\uparrow$} & \multicolumn{2}{c}{APD$\uparrow$} & \multicolumn{2}{c}{OA$\uparrow$} \\
\midrule
MoGe-3~\cite{kong_moge-3_2026} & Track-On-R & \underline{12.8}\,/ & \textbf{15.4} & 18.3\,/ & \textbf{22.1} & \underline{71.1}\,/ & \textbf{75.6} & \underline{29.8}\,/ & 29.9 & \underline{39.6}\,/ & 39.6 & 89.8\,/ & 89.8 & \underline{15.5}\,/ & \underline{17.7} & \underline{24.0}\,/ & \underline{26.6} & 80.3\,/ & 81.6 & \underline{19.4}\,/ & \textbf{21.0} & \underline{27.3}\,/ & \underline{29.4} & 80.4\,/ & 82.3 \\
 & TAPNext++-512\textsuperscript{\ref{fn:tnpp}} & 12.3\,/ & 13.8 & \underline{18.5}\,/ & \underline{20.9} & 58.2\,/ & 60.0 & \textbf{31.3}\,/ & \underline{30.4} & \textbf{41.0}\,/ & \underline{40.1} & 89.5\,/ & 89.1 & \textbf{16.7}\,/ & \textbf{18.6} & \textbf{25.4}\,/ & \textbf{27.6} & 83.2\,/ & 83.6 & \textbf{20.1}\,/ & \textbf{21.0} & \textbf{28.3}\,/ & \textbf{29.5} & 77.0\,/ & 77.6 \\
\midrule
LingBot-Map~\cite{chen_lingbotmap_2026}\textsuperscript{\ref{fn:lingbot}} & Track-On-R & 9.3\,/ & 11.7 & 14.7\,/ & 17.9 & 67.2\,/ & 71.3 & 28.3\,/ & 30.2 & 38.0\,/ & 39.8 & 89.9\,/ & 90.0 & 11.9\,/ & 13.2 & 19.4\,/ & 21.0 & 81.3\,/ & 83.5 & 16.5\,/ & \underline{18.4} & 24.0\,/ & 26.2 & 79.5\,/ & 81.6 \\
 & TAPNext++-512\textsuperscript{\ref{fn:tnpp}} & 8.7\,/ & 10.2 & 14.6\,/ & 16.6 & 54.0\,/ & 56.7 & 29.3\,/ & \textbf{31.1} & 38.9\,/ & \textbf{40.5} & 89.7\,/ & 89.4 & 13.2\,/ & 13.6 & 21.0\,/ & 21.4 & \underline{84.4}\,/ & \underline{85.5} & 17.1\,/ & 18.3 & 24.8\,/ & 26.2 & 76.0\,/ & 77.2 \\
\midrule
TTT3R~\cite{chen_2025_ttt3r} & Track-On-R & 10.0\,/ & 11.0 & 15.4\,/ & 17.1 & 68.2\,/ & 72.5 & 22.0\,/ & 23.0 & 30.4\,/ & 31.4 & \textbf{92.8}\,/ & \textbf{92.1} & 9.7\,/ & 11.3 & 16.3\,/ & 18.3 & 79.8\,/ & 82.7 & 13.9\,/ & 15.1 & 20.7\,/ & 22.3 & 80.3\,/ & \underline{82.4} \\
 & TAPNext++-512\textsuperscript{\ref{fn:tnpp}} & 9.3\,/ & 9.8 & 14.7\,/ & 15.9 & 54.3\,/ & 57.4 & 22.7\,/ & 23.6 & 30.9\,/ & 32.1 & 92.2\,/ & \underline{91.4} & 10.2\,/ & 12.1 & 16.9\,/ & 19.5 & 82.4\,/ & 84.1 & 14.1\,/ & 15.2 & 20.8\,/ & 22.5 & 76.3\,/ & 77.6 \\
\midrule
OVGGT~\cite{lu_ovggt_2026} & Track-On-R & \textbf{12.9}\,/ & \underline{14.0} & \textbf{18.7}\,/ & 20.5 & \textbf{71.5}\,/ & \underline{74.5} & 15.6\,/ & 16.9 & 23.9\,/ & 25.3 & 86.2\,/ & 86.3 & 13.0\,/ & 15.1 & 20.5\,/ & 23.3 & 84.3\,/ & 84.0 & 13.8\,/ & 15.3 & 21.0\,/ & 23.0 & \underline{80.7}\,/ & 81.6 \\
 & TAPNext++-512\textsuperscript{\ref{fn:tnpp}} & 12.0\,/ & 12.5 & 17.9\,/ & 19.2 & 57.3\,/ & 58.9 & 15.3\,/ & 16.9 & 23.5\,/ & 25.3 & 85.5\,/ & 85.7 & 14.1\,/ & 15.7 & 21.7\,/ & 24.0 & \textbf{86.7}\,/ & \textbf{86.4} & 13.8\,/ & 15.0 & 21.0\,/ & 22.8 & 76.5\,/ & 77.0 \\
\midrule
CUT3R~\cite{wang_cut3r_2025} & Track-On-R & 9.8\,/ & 11.0 & 15.3\,/ & 17.1 & 68.2\,/ & 72.8 & 21.8\,/ & 22.6 & 30.0\,/ & 30.9 & \textbf{92.8}\,/ & \textbf{92.1} & 9.3\,/ & 10.3 & 15.6\,/ & 16.9 & 81.5\,/ & 83.5 & 13.6\,/ & 14.6 & 20.3\,/ & 21.6 & \textbf{80.8}\,/ & \textbf{82.8} \\
 & TAPNext++-512\textsuperscript{\ref{fn:tnpp}} & 9.1\,/ & 9.8 & 14.5\,/ & 15.8 & 54.2\,/ & 57.5 & 22.3\,/ & 23.1 & 30.4\,/ & 31.6 & \underline{92.3}\,/ & \underline{91.4} & 9.7\,/ & 11.2 & 16.1\,/ & 18.1 & 83.4\,/ & 85.3 & 13.7\,/ & 14.7 & 20.3\,/ & 21.8 & 76.6\,/ & 78.1 \\
\midrule
Video Depth Anything~\cite{chen_vda_2025} & Track-On-R & 7.0\,/ & 9.7 & 11.9\,/ & 15.5 & 68.3\,/ & 72.1 & 18.3\,/ & 19.5 & 26.1\,/ & 27.7 & 90.6\,/ & 90.4 & 10.3\,/ & 11.3 & 17.5\,/ & 18.7 & 81.7\,/ & 82.4 & 11.9\,/ & 13.5 & 18.5\,/ & 20.6 & 80.2\,/ & 81.6 \\
 & TAPNext++-512\textsuperscript{\ref{fn:tnpp}} & 7.6\,/ & 8.7 & 13.3\,/ & 14.6 & 55.2\,/ & 57.0 & 19.8\,/ & 19.9 & 27.8\,/ & 28.2 & 90.4\,/ & 89.9 & 10.6\,/ & 11.8 & 17.8\,/ & 19.4 & 83.7\,/ & 84.0 & 12.7\,/ & 13.5 & 19.6\,/ & 20.7 & 76.4\,/ & 77.0 \\
\midrule
FlashDepth~\cite{chou_2025_flashdepth} & Track-On-R & 6.9\,/ & 8.5 & 12.0\,/ & 14.5 & 62.7\,/ & 66.3 & 20.2\,/ & 20.6 & 28.3\,/ & 28.9 & 89.4\,/ & 88.8 & 11.8\,/ & 12.2 & 19.4\,/ & 20.0 & 81.7\,/ & 82.4 & 13.0\,/ & 13.8 & 19.9\,/ & 21.1 & 77.9\,/ & 79.2 \\
 & TAPNext++-512\textsuperscript{\ref{fn:tnpp}} & 6.8\,/ & 7.6 & 12.4\,/ & 13.7 & 51.6\,/ & 53.5 & 20.8\,/ & 21.0 & 28.9\,/ & 29.4 & 89.1\,/ & 88.2 & 11.9\,/ & 13.1 & 19.5\,/ & 21.1 & 83.3\,/ & 83.8 & 13.2\,/ & 13.9 & 20.3\,/ & 21.4 & 74.7\,/ & 75.2 \\
\bottomrule
\end{tabular}}
\end{table*}

\noindent\textbf{Standard Protocol.} To enable direct comparison with prior work, we evaluate our causal method under the standard bidirectional protocol~\cite{koppula_tapvid-3d_2024}.
Since queries can occur mid-sequence, we run independent causal forward and backward passes and align them using a single clip-level scale factor computed from the median log-ratio of their corrected depths.
Predicted 3D points are aligned to ground truth via a single per-clip median scale factor. %
Since only one global factor is applied per clip, any temporal scale drift remains fully penalized.

\noindent\textbf{Online Protocol.} To evaluate true causal streaming performance, we introduce an online protocol that differs from the standard setup in two ways: (1) every track is queried strictly at its first visible frame, and (2) predictions must be generated sequentially frame-by-frame without access to future frames or retroactive optimization over past states.
Similarly, we still penalize temporal drift by applying a single per-clip median scale alignment.

\subsection{Point Tracking in 3D}
\label{sec:tapvid3d}
\noindent\textbf{Online Point Tracking in 3D.} \Cref{tab:online_protocol} presents the first genuinely online TAPVid-3D evaluation, where each track is scored strictly forward from its first visible frame in a single causal pass.\footnote{\label{fn:lingbot}LingBot-Map processes its first 8 frames jointly.}
Because no existing 3D tracker reports causal online results, we establish baselines by lifting 2D tracks into 3D with released depth models, spanning per-frame estimators (e.g., MoGe-3), sliding-window models (LingBot-Map), and streaming architectures (e.g., OVGGT), using our proposed WASO method for depth-scale refinement across two 2D tracker combinations (TAPNext++-512 and Track-On-R).

Across all subsets in \cref{tab:online_protocol}, WASO-refined combinations of the single-frame estimator MoGe-3 with either TAPNext++-512 or Track-On-R achieve peak AJ and APD, outperforming WASO-refined native streaming and sliding-window models due to MoGe-3's superior per-frame depth quality and WASO's temporal scale consistency.
Together, these results establish the first standardized benchmark comparing diverse depth and tracking architectures under a unified, causal online protocol.

\begin{table*}[t]
\centering
\scriptsize
\setlength{\tabcolsep}{2pt}
\caption{\textbf{TAPVid-3D, standard protocol}, every cell reports \emph{minival / full split} (``--'' indicates missing values). %
AJ, APD and OA (\%) per subset and the combined average.
Ours runs a causal forward pass and a causal pass over the reversed clip, each online in its direction (\emph{Online}). %
Published rows as reported in the cited papers. %
$^*$\,only the frames from the query frame on are scored (minival); in this setting, our WASO with TAPNext++-512 + MoGe-3 reaches $22.4$ AJ. %
Bold / underlined: best / second-best minival and full-split value per column.}
\label{tab:tapvid3d}
\resizebox{\textwidth}{!}{%
\begin{tabular}{lcr@{\,}l r@{\,}l r@{\,}l r@{\,}l r@{\,}l r@{\,}l r@{\,}l r@{\,}l r@{\,}l r@{\,}l r@{\,}l r@{\,}l}
\toprule
 & & \multicolumn{6}{c}{DriveTrack} & \multicolumn{6}{c}{ADT} & \multicolumn{6}{c}{Panoptic Studio} & \multicolumn{6}{c}{Average} \\
\cmidrule(lr){3-8} \cmidrule(lr){9-14} \cmidrule(lr){15-20} \cmidrule(lr){21-26}
Method & Online & \multicolumn{2}{c}{AJ$\uparrow$} & \multicolumn{2}{c}{APD$\uparrow$} & \multicolumn{2}{c}{OA$\uparrow$} & \multicolumn{2}{c}{AJ$\uparrow$} & \multicolumn{2}{c}{APD$\uparrow$} & \multicolumn{2}{c}{OA$\uparrow$} & \multicolumn{2}{c}{AJ$\uparrow$} & \multicolumn{2}{c}{APD$\uparrow$} & \multicolumn{2}{c}{OA$\uparrow$} & \multicolumn{2}{c}{AJ$\uparrow$} & \multicolumn{2}{c}{APD$\uparrow$} & \multicolumn{2}{c}{OA$\uparrow$} \\
\midrule
Ours, Track-On-R + MoGe-3 & \cmark & 18.6\,/ & \underline{20.6} & 26.2\,/ & \underline{29.4} & 82.1\,/ & 83.3 & 28.5\,/ & \underline{29.0} & 38.6\,/ & \underline{39.3} & \underline{89.7}\,/ & 90.1 & 16.9\,/ & 18.1 & \underline{26.9}\,/ & 28.2 & 82.0\,/ & 83.1 & 21.4\,/ & \underline{22.6} & 30.6\,/ & \underline{32.3} & 84.6\,/ & 85.5 \\
Ours, TAPNext++-512\textsuperscript{\ref{fn:tnpp}} + MoGe-3 & \cmark & \underline{20.1}\,/ & \textbf{21.3} & \underline{28.9}\,/ & \textbf{30.4} & 80.3\,/ & 82.6 & \underline{29.5}\,/ & \textbf{29.9} & 39.4\,/ & \textbf{40.0} & \underline{89.7}\,/ & 90.2 & \underline{17.3}\,/ & \underline{18.5} & \textbf{27.2}\,/ & \underline{28.7} & 83.3\,/ & 84.1 & \underline{22.3}\,/ & \textbf{23.2} & \underline{31.8}\,/ & \textbf{33.0} & 84.4\,/ & 85.6 \\
\midrule
ARROW~\cite{fradlin_arrow_2026} & \xmark & \textbf{24.1}\,/ & -- & \textbf{35.0}\,/ & -- & 81.6\,/ & -- & \textbf{36.0}\,/ & -- & \textbf{47.3}\,/ & -- & \textbf{90.2}\,/ & -- & 14.1\,/ & -- & 20.1\,/ & -- & \underline{87.0}\,/ & -- & \textbf{24.8}\,/ & -- & \textbf{34.1}\,/ & -- & 86.3\,/ & -- \\
TrackEverything~\cite{jain_trackeverything_2026} + VGGT-$\Omega$~\cite{wang_vggt-omega_2026} & \xmark & 18.9$^*$\,/ & -- & 26.5$^*$\,/ & -- & \underline{83.1$^*$}\,/ & -- & 29.1$^*$\,/ & -- & \underline{40.0$^*$}\,/ & -- & 88.9$^*$\,/ & -- & \textbf{17.7$^*$}\,/ & -- & \textbf{27.2$^*$}\,/ & -- & \textbf{87.1$^*$}\,/ & -- & 21.9$^*$\,/ & -- & 31.2$^*$\,/ & -- & \underline{86.4$^*$}\,/ & -- \\
BootsTAPIR~\cite{doersch_bootstap_2024} + ZoeDepth~\cite{bhat_zoedepth_nodate}\cite{koppula_tapvid-3d_2024} & \xmark & 5.1\,/ & 5.4 & 8.7\,/ & 9.2 & \textbf{83.5}\,/ & 85.3 & 8.6\,/ & 9.9 & 14.5\,/ & 16.3 & 86.9\,/ & 86.5 & 10.2\,/ & 11.3 & 17.7\,/ & 19.0 & 82.0\,/ & 82.7 & 8.0\,/ & 8.8 & 13.6\,/ & 14.8 & 84.1\,/ & 84.8 \\
BootsTAPIR~\cite{doersch_bootstap_2024} + COLMAP~\cite{schoenberger_2016_sfm}\cite{koppula_tapvid-3d_2024} & \xmark & 9.3\,/ & 11.8 & 15.1\,/ & 18.6 & \textbf{83.5}\,/ & 83.8 & 7.3\,/ & 9.1 & 11.5\,/ & 14.5 & 76.3\,/ & 78.6 & 6.2\,/ & 6.9 & 10.6\,/ & 11.6 & 78.7\,/ & 81.8 & 7.6\,/ & 9.3 & 12.4\,/ & 14.9 & 79.5\,/ & 81.4 \\
L4P~\cite{badki_l4p_2025} & \xmark & --\,/ & 6.5 & --\,/ & 11.3 & --\,/ & \underline{87.8} & --\,/ & 11.1 & --\,/ & 17.7 & --\,/ & 90.3 & --\,/ & 18.4 & --\,/ & 28.1 & --\,/ & \textbf{87.5} & 10.9\,/ & 12.0 & 17.5\,/ & 19.0 & \textbf{87.6}\,/ & \underline{88.5} \\
FST~\cite{huang_2026_CVPR} & \xmark & --\,/ & 18.2 & --\,/ & 28.5 & --\,/ & 81.1 & --\,/ & 21.0 & --\,/ & 30.5 & --\,/ & 90.6 & --\,/ & 17.8 & --\,/ & 27.7 & --\,/ & 84.9 & 17.9\,/ & 19.0 & 27.5\,/ & 28.9 & 85.5\,/ & 85.5 \\
TAPIP3D-world~\cite{zhang_tapip3d_2025} + MegaSaM~\cite{li_megasam_2024} & \xmark & --\,/ & 14.9 & --\,/ & 21.8 & --\,/ & 82.6 & --\,/ & 23.5 & --\,/ & 32.8 & --\,/ & \underline{91.2} & --\,/ & 18.1 & --\,/ & 27.7 & --\,/ & 85.5 & --\,/ & 18.8 & --\,/ & 27.4 & --\,/ & 86.4 \\
SpatialTrackerV2~\cite{xiao_spatialtrackerv2_2025} & \xmark & --\,/ & 17.6 & --\,/ & 26.1 & --\,/ & \textbf{90.8} & --\,/ & 24.6 & --\,/ & 34.7 & --\,/ & \textbf{93.6} & --\,/ & \textbf{21.9} & --\,/ & \textbf{32.1} & --\,/ & \underline{87.4} & --\,/ & 21.4$^\S$ & --\,/ & 31.0 & --\,/ & \textbf{90.6} \\
DELTA~\cite{ngo_delta_2024} + UniDepth~\cite{piccinelli_unidepth_2024} & \xmark & --\,/ & 14.6 & --\,/ & 22.5 & --\,/ & 85.8 & --\,/ & 16.6 & --\,/ & 24.4 & --\,/ & 86.8 & --\,/ & 8.2 & --\,/ & 15.0 & --\,/ & 76.4 & --\,/ & 13.1 & --\,/ & 20.6 & --\,/ & 83.0 \\
DELTAv2~\cite{ngo2024delta} + UniDepth~\cite{piccinelli_unidepth_2024} & \xmark & --\,/ & 15.6 & --\,/ & 23.8 & --\,/ & 84.6 & --\,/ & 17.0 & --\,/ & 24.7 & --\,/ & 87.2 & --\,/ & 7.7 & --\,/ & 14.4 & --\,/ & 74.1 & --\,/ & 13.4 & --\,/ & 21.0 & --\,/ & 82.0$^\S$ \\
\bottomrule
\end{tabular}}
\end{table*}

\noindent\textbf{Standard Point Tracking in 3D.} In \cref{tab:tapvid3d}, we compare our best performing online configurations (MoGe-3 + Track-On-R/TAPNext++-512\footnote{\label{fn:tnpp}TAPNext++ runs a single pass over the clip with the query list provided upfront, following its official implementation.} + WASO) against existing offline trackers under the standard bidirectional TAPVid-3D protocol.
Notably, the resulting offline AJ scores remain comparable to our single-pass online results. %
Although offline methods leverage full-sequence context and optimize the tracks over all frames jointly, our causal WASO-refined pipeline achieves state-of-the-art AJ and APD across both splits, trailing only concurrent offline work~\cite{fradlin_arrow_2026} on \textit{minival}.
Our slightly lower OA stems from WASO's depth consistency filter, which flags tracks as occluded whenever depth estimates fluctuate abruptly across causally consecutive frames.
Overall, these results demonstrate that our approach can match or surpass offline architectures.

\subsection{Ablations}
\label{sec:ablation}
We ablate WASO to validate our design choices and assess each component's contribution.

\noindent\textbf{Plain Lifting vs. WASO.} In \cref{fig:grid} we report the gains achieved when we apply WASO to plain lifted tracks for a combination of current online 2D trackers with single-frame and streaming depth models on TAPVid-3D minival.
We observe that correcting only the frame scale substantially improves AJ (measured with the standard protocol) for every variant, which is further boosted with the depth filtering.
In terms of 2D trackers, TAPNext++ inferred on $512$ sized images performs best, followed by Track-On-R. %
The impact of our correction is further visualized when the upper bound, marked as squares in \cref{fig:grid}, is taken into account.
Averaged over all trackers and depth models, WASO recovers $57\,\%$ of the potential per-frame scale gap, highlighting the effectiveness of our approach to recover the identified cost associated with going online in 3D point tracking.

\begin{table}[t]
\centering
\footnotesize
\setlength{\tabcolsep}{4pt}
\caption{\textbf{Ablation on anchors} measuring AJ (\%) on the online protocol with WASO but no depth filtering on TAPVid-3D minival with Track-On-R + MoGe-3. 
(a) Size of the $n{\times}n$ cell-centred anchor grid ablated, everything else held constant.
We obtain the fps numbers on one A100 (averaged over 15 clips). 
$^\ddagger$\,the deployed layout, every second point of a $16{\times}16$ grid (cell-centred: $18.7$). 
(b) Ablation on WASO anchor point choice with $\hat S_t$ applied to every track. 
Bold / underlined: best / second-best per column.}
\label{tab:ablation_waso}
\begin{tabular}{l cccc c}
\toprule
Variant & Drive & ADT & PStud & Mean$\uparrow$ & Fps$\uparrow$ \\
\midrule
plain lift & 11.7 & 22.8 & 8.7 & 14.4 & 4.5 \\
\midrule
\multicolumn{6}{l}{\emph{(a) Anchor grid}} \\
No anchors (queries only) & 12.0 & 28.5 & 13.1 & 17.9 & \textbf{4.3} \\
$2{\times}2$ & 12.0 & \underline{29.0} & 13.6 & 18.2 & \textbf{4.3} \\
$4{\times}4$ & 11.9 & \textbf{29.3} & 13.7 & 18.3 & \textbf{4.3} \\
$8{\times}8$$^\ddagger$ & 12.6 & 27.9 & 15.7 & \underline{18.8} & \underline{4.1} \\
$16{\times}16$ & \underline{13.6} & 27.0 & \underline{16.1} & \textbf{18.9} & 3.6 \\
$32{\times}32$ & \textbf{14.6} & 26.1 & 16.0 & \textbf{18.9} & 2.3 \\
\midrule
\multicolumn{6}{l}{\emph{(b) Dynamic point filtering}} \\
GT moving queries removed & 12.7 & 26.6 & \textbf{16.4} & 18.6 & -- \\
GT static queries, no anchors & 12.3 & 26.7 & 9.3 & 16.1 & -- \\
\bottomrule
\end{tabular}
\end{table}

The following ablations are run under the online protocol, reporting AJ on minival per subset, for Track-On-R with MoGe-3 and WASO without depth filtering.

\noindent\textbf{Anchor Grid.} Applying WASO only to the queries already improves the performance from $14.4$ to $17.9$ AJ (\cref{tab:ablation_waso}).
While a denser grid progressively leads to increasing AJ, it comes at the cost of decreasing speed as measured in frames per second (fps).
Hence, our choice for an $8{\times}8$ grid is confirmed as striking the balance between performance accuracy and inference time.
As expected, a denser anchor grid improves performance on DriveTrack and PStudio.
On ADT, however, it lowers AJ exclusively on moving queries (\cref{sec:supp_ablation}).
We attribute this to how the anchor density governs the PnP pose fit: with a sparse grid, query points on slowly moving hand-held objects account for a sizeable share of the RANSAC inliers, allowing the estimated pose and scale $\hat S_t$ to partially adapt to the moving foreground.
With a dense grid, the static background dominates the consensus, causing $87\,\%$ of the moving query points to fail reprojection and be culled after the minimum of $4$ frames.
Consequently, $\hat S_t$ locks strictly to the static scene (\cref{eq:scale}), leaving monocular depth scale discrepancies on moving objects uncorrected.

\noindent\textbf{Dynamic Point Filtering.} WASO never has access to static labels: %
RANSAC alone identifies static points in the world map, which thus contribute to the scale correction.
Excluding the ground-truth moving points from its map leaves the result unchanged ($18.6$ vs.\ $18.8$, \cref{tab:ablation_waso}), so the outlier rejection with the reprojection check already discards the movers that matter.
We find this to be a genuinely interesting observation as this makes learning these labels obsolete.
We attribute this capability to the strong 2D tracking performance that our pipeline builds upon.
Restricting WASO (without additional anchors) further to the ground-truth static query tracks drops it to $16.1$.
This is mainly observed on PStudio where this leads to too few registered points.

We conclude that our design choice to add a sparse anchor grid is beneficial especially when too few static points are available in the query tracks.
Furthermore, WASO does not need to know or for that matter learn which points are static or moving, as we can discard the movers that matter.

\subsection{Beyond 3D Point Tracking}
\label{sec:vdepth}
Beyond 3D point tracking, we further evaluate WASO on video depth and camera pose estimation.

\noindent\textbf{Video Depth Estimation.} Because depth-scale inconsistency is fundamentally a video-level phenomenon, our WASO framework naturally extends to video depth estimation.
We evaluate existing streaming approaches with and without WASO to isolate its impact, following the standard evaluation protocol~\cite{xiao_spatialtrackerv2_2025,zhang_monst3r_2025,wang_cut3r_2025} with scale and shift aligned per sequence.
\Cref{tab:vdepth} reports the \textit{Abs Rel} and \textit{$\delta < 1.25$}~\cite{eigen_depth_2014} on Sintel~\cite{butler_sintel_2012}, KITTI~\cite{geiger_kitti_2012}, Bonn~\cite{palazzolo_bonn_2019}, and TUM Dynamics~\cite{sturm_tum_2012}, with a single shared scale-and-shift alignment per sequence~\cite{xiao_spatialtrackerv2_2025} to penalize temporal scale inconsistency.
WASO improves both metrics across Sintel, Bonn, and TUM in 10 out of 12 combinations.
Combined with general improvements in accuracy thresholds ($\delta$), these results demonstrate that WASO effectively broadens its utility to general video depth estimation.
On KITTI, however, WASO experiences a slight performance drop.
We hypothesize this stems from the interaction between KITTI's dominant forward motion and the distance-dependent error characteristics of monocular depth models: as objects approach across a wide depth range, temporal shifts in monocular depth accuracy disrupt multi-frame scale consistency.
Since WASO implicitly assumes a time-invariant relative error for each anchor, it misinterprets these dynamic accuracy fluctuations as true frame-level scale variations.
Notably, this failure mode is confined to long-range forward motion without compromising WASO's gains across other domains.
\begin{table}[t]
\centering
\scriptsize
\setlength{\tabcolsep}{2pt}
\caption{\textbf{Video depth estimation.}
Reporting Abs Rel and $\delta{<}1.25$ (\%) for models natively and with their estimations scaled based on WASO (anchors tracked with Track-On-R).
Bold: the better of each model with and without WASO.}
\label{tab:vdepth}
\resizebox{\linewidth}{!}{%
\begin{tabular}{l cc cc cc cc}
\toprule
 & \multicolumn{2}{c}{Sintel} & \multicolumn{2}{c}{KITTI} & \multicolumn{2}{c}{Bonn} & \multicolumn{2}{c}{TUM dyn.} \\
\cmidrule(lr){2-3} \cmidrule(lr){4-5} \cmidrule(lr){6-7} \cmidrule(lr){8-9}
Method & Rel$\downarrow$ & $\delta\uparrow$ & Rel$\downarrow$ & $\delta\uparrow$ & Rel$\downarrow$ & $\delta\uparrow$ & Rel$\downarrow$ & $\delta\uparrow$ \\
\midrule
Video Depth Anything~\cite{chen_vda_2025} & 0.287 & 56.8 & \textbf{0.094} & \textbf{93.8} & 0.087 & 94.8 & 0.126 & 91.2 \\
\quad + WASO & \textbf{0.285} & \textbf{59.0} & 0.098 & 93.4 & \textbf{0.078} & \textbf{95.8} & \textbf{0.118} & \textbf{91.7} \\
\midrule
CUT3R~\cite{wang_cut3r_2025} & 0.541 & \textbf{53.9} & \textbf{0.113} & \textbf{87.7} & 0.070 & \textbf{96.4} & \textbf{0.110} & \textbf{87.2} \\
\quad + WASO & \textbf{0.473} & 53.8 & 0.133 & 81.8 & \textbf{0.064} & 92.9 & 0.122 & 83.8 \\
\midrule
OVGGT~\cite{lu_ovggt_2026} & 0.285 & 60.1 & 0.121 & \textbf{85.1} & 0.059 & 96.8 & 0.098 & 91.8 \\
\quad + WASO & \textbf{0.268} & \textbf{63.5} & \textbf{0.120} & 84.3 & \textbf{0.050} & \textbf{97.1} & \textbf{0.083} & \textbf{92.6} \\
\midrule
MoGe-3~\cite{kong_moge-3_2026} & 0.455 & 55.1 & \textbf{0.053} & \textbf{98.0} & 0.058 & 96.7 & \textbf{0.108} & \textbf{89.6} \\
\quad + WASO & \textbf{0.314} & \textbf{63.5} & 0.059 & 97.7 & \textbf{0.056} & \textbf{96.9} & 0.109 & 87.8 \\
\bottomrule
\end{tabular}}
\end{table}

\label{sec:poses}
\noindent\textbf{Camera Pose Estimation.} %
WASO's per-frame scale registration step naturally yields camera poses as a byproduct of the PnP alignment between 2D tracks and the 3D anchor map.
In \cref{tab:poses}, we evaluate these estimated trajectories on Sintel and TUM Dynamics using \textit{Absolute Trajectory Error (ATE)} and \textit{Relative Pose Error (RPE)}~\cite{sturm_tum_2012}. %
Following standard practice~\cite{xiao_spatialtrackerv2_2025,zhang_efficiently_2025}, predicted trajectories are aligned to ground truth via a $\mathrm{Sim}(3)$ transformation.

For streaming or geometric models that natively track structure and pose, WASO generally improves camera trajectory accuracy on Sintel.
On TUM Dynamics, however, overall pose accuracy degrades due to three sequences heavily dominated by moving people, whose dynamic foreground motion corrupts the static background correspondences required for robust rigid PnP.
Excluding those sequences (denoted as TUM dyn.$-$ in \cref{tab:poses}), WASO again matches or improves upon the base methods, identifying scenes dominated by large moving objects as a limitation. %

Crucially, because WASO's framework is agnostic to the underlying depth predictor, it enables single-frame depth models, which lack any native mechanism for camera tracking, to estimate camera poses out of the box (\cref{tab:poses}, bottom).
Pairing a standard single-frame depth model with WASO yields trajectory accuracy that is competitive with, and even surpasses, dedicated pose-estimation models.
This demonstrates that causal anchor registration successfully extends static depth estimators into camera-tracking systems without specialized training.
\begin{table}[t]
\centering
\scriptsize
\setlength{\tabcolsep}{1.5pt}
\caption{\textbf{Camera pose estimation.}
Reporting metrics natively obtained from the models and with WASO applied (anchors tracked with Track-On-R).
TUM dyn.$^-$ (ATE only) excludes three sequences.
Bold: the better of each model with and without WASO.}
\label{tab:poses}
\resizebox{\linewidth}{!}{%
\begin{tabular}{l ccc ccc c}
\toprule
 & \multicolumn{3}{c}{Sintel} & \multicolumn{3}{c}{TUM Dynamics} & \textcolor{gray}{\shortstack{TUM\\dyn.$^-$}} \\
\cmidrule(lr){2-4} \cmidrule(lr){5-7} \cmidrule(lr){8-8}
Method & ATE$\downarrow$ & RPE$_t\downarrow$ & RPE$_r\downarrow$ & ATE$\downarrow$ & RPE$_t\downarrow$ & RPE$_r\downarrow$ & \textcolor{gray}{ATE$\downarrow$} \\
\midrule
CUT3R~\cite{wang_cut3r_2025} & 0.216 & 0.072 & \textbf{0.61} & \textbf{0.043} & \textbf{0.013} & \textbf{0.41} & \textcolor{gray}{0.034} \\
\quad + WASO & \textbf{0.190} & \textbf{0.065} & 0.70 & 0.049 & 0.034 & 1.03 & \textcolor{gray}{\textbf{0.028}} \\
\midrule
TTT3R~\cite{chen_2025_ttt3r} & 0.198 & 0.084 & 0.70 & \textbf{0.027} & \textbf{0.012} & \textbf{0.38} & \textcolor{gray}{0.022} \\
\quad + WASO & \textbf{0.186} & \textbf{0.055} & \textbf{0.54} & 0.045 & 0.031 & 0.89 & \textcolor{gray}{0.022} \\
\midrule
OVGGT~\cite{lu_ovggt_2026} & 0.256 & 0.104 & 0.89 & \textbf{0.027} & \textbf{0.015} & \textbf{0.38} & \textcolor{gray}{0.019} \\
\quad + WASO & \textbf{0.163} & \textbf{0.052} & \textbf{0.48} & 0.037 & 0.022 & 0.91 & \textcolor{gray}{\textbf{0.012}} \\
\midrule
\multicolumn{8}{l}{\emph{depth-only models} + WASO} \\
MoGe-3~\cite{kong_moge-3_2026} & 0.178 & 0.047 & 0.49 & 0.040 & 0.024 & 0.94 & \textcolor{gray}{0.011} \\
Video Depth Anything~\cite{chen_vda_2025} & 0.198 & 0.071 & 0.55 & 0.033 & 0.021 & 0.76 & \textcolor{gray}{0.010} \\
\bottomrule
\end{tabular}}
\end{table}

\section{Conclusion}
\label{sec:conclusion}
In this paper, we addressed a previously overlooked question: what does it cost to go online in 3D point tracking? 
Through ground-truth oracle analysis, we identified per-frame depth scale drift in single-frame and streaming depth models as the performance bottleneck. 
To overcome this, we proposed \acs{waso}, a training-free, tracker- and depth-agnostic module that causally corrects scale inconsistencies by registering frame-level predictions against a first-frame world map using PnP and RANSAC on tracked anchors. 
To the best of our knowledge, this work presents the first systematic online 3D point tracking evaluation on TAPVid-3D. 
Combined with modern 2D trackers and depth estimators, \acs{waso} achieves state-of-the-art performance on the standard TAPVid-3D full split and competitive results on minival, with comprehensive ablation studies validating each design choice. 
Furthermore, we demonstrated that the same causal registration improves temporal video-depth consistency and enables camera pose estimation out of the box.

\section*{Acknowledgements}
\noindent\textbf{LLM Usage Statement.}
We used LLMs as coding and writing assistants to write and debug parts of the training, evaluation and plotting code and of the experiment scripts.
The authors checked all code changes and results, verified every reported number against the experiment outputs and every reference against its source, and take full responsibility for the content of this paper.

{
    \small
    \bibliographystyle{ieeenat_fullname}
    \bibliography{references}
}

\clearpage
\appendix
\twocolumn[{\centering\Large\textbf{Appendix}\par\vspace{1.0em}}]
\setcounter{section}{0}
\renewcommand{\thesection}{\Alph{section}}  %

\section{Implementation details}
\label[supsection]{sec:supp_impl}
\paragraph{Models.}
All models are evaluated using their officially released weights and inference code without fine-tuning. 
Each model receives the original TAPVid-3D frames ($512{\times}512$ for ADT, $1920{\times}1280$ for DriveTrack, and $640{\times}360$ for PStudio) and resizes them to its native input resolution without cropping, ensuring that every depth map preserves the full field of view. 
For 2D tracking, Track-On-R runs its official online predictor frame by frame with a $72$-frame point memory, internally bilinearly resizing frames to $384{\times}512$ (without preserving aspect ratio) and returning tracks in original image coordinates; queries and anchors are initialized upon their first visible frame. 
TAPNext++ processes square frames of $512{\times}512$ (TAPNext++-512) or $256{\times}256$ pixels using its recurrent state, with all queries provided upfront as in its official implementation. 
For single-frame depth, MoGe-3 predicts each frame independently in fp16 (resized to width $518$ while preserving aspect ratio), conditioned on the field of view derived from the ground-truth focal length. 
The streaming baselines operate causally: OVGGT and LingBot-Map run at width $518$ (with LingBot-Map jointly processing the first $8$ frames and maintaining a $64$-frame key-value window), CUT3R and TTT3R run at width $512$ with their recurrent states, Video Depth Anything (metric ViT-L) runs in streaming mode at resolution $518$, and FlashDepth runs at height $518$.

\paragraph{Coordinates and intrinsics.}
The 2D tracker outputs trajectories in original image pixel coordinates. 
We map these coordinates onto a $256{\times}256$ grid (scaling $x$ by $256/W$ and $y$ by $256/H$) and rescale the ground-truth intrinsics accordingly ($f_x, c_x$ by $256/W$; $f_y, c_y$ by $256/H$). 
Each depth map is sampled bilinearly at the mapped track locations and unprojected using the rescaled intrinsics; because image coordinates and intrinsics undergo identical per-axis scaling, the resulting 3D point is identical to unprojecting in original pixel coordinates. 
Evaluation follows the official TAPVid-3D protocol: a predicted 3D point $\hat X$ for a visible ground-truth point $X$ is considered correct at threshold $\delta \in \{1, 2, 4, 8, 16\}$ if
\begin{equation*}
  \bigl\lVert s\,\hat X - X \bigr\rVert < \delta \, \frac{Z}{\sqrt{f_x f_y}}, \qquad s = \frac{\operatorname{median} \lVert X \rVert}{\operatorname{median} \lVert \hat X \rVert},
\end{equation*}
where $s$ is a single clip-level scale factor computed over all mutually visible points, $Z$ is the ground-truth depth, and $f_x, f_y$ are the ground-truth focal lengths uniformly scaled so that the shorter image side is $256$ pixels.

\paragraph{WASO.}
For registration, we apply OpenCV's PnP with RANSAC ($200$ iterations, confidence $0.999$, and a $1$\,px inlier threshold), initializing with EPnP~\cite{lepetit_2009_EPnP} on the first registered frame and the previous pose thereafter, followed by Levenberg-Marquardt refinement on the inliers. 
A frame requires at least $12$ inliers to be registered and to update its scale. 
Any map point visible for at least $4$ frames that acts as an inlier in fewer than a quarter of them is culled. 
If registration fails, a frame-to-frame fallback performs PnP against the previous frame's points with a $4$\,px threshold. 
Anchors are seeded on an $8{\times}8$ grid (every second cell center of a $16{\times}16$ grid) at frame $0$ and every $32$ frames thereafter, as well as whenever fewer than $32$ active anchors remain visible (checked every $8$ frames). 
Finally, the causal depth filter (\cref{eq:abstain}) uses a threshold of $\tau_a = 0.05$.

\paragraph{Static and moving points.}
A track is classified as static at frame $t$ if its ground-truth 3D world position, computed using the ground-truth camera poses, displaces by less than $2\%$ of its depth within a $\pm 5$-frame window; normalizing by depth accounts for distance-dependent annotation noise. 
For frames with fewer than three visible static points, the oracle scale $S_t$ is linearly interpolated from neighboring frames. 
In \cref{fig:teaser}~(right), the per-frame static-point scale is reported as the median across the $144$ of $150$ minival clips containing more than five static points, excluding six DriveTrack clips where annotations lie almost entirely on a single tracked vehicle.

\section{Evaluation protocols}
\label[supsection]{sec:supp_eval}
\paragraph{TAPVid-3D splits.}
Minival consists of $50$ clips per subset ($150$ in total). 
Our full split comprises the remaining $4{,}419$ videos of the $4{,}569$-video dataset after excluding minival, specifically $1{,}906$ ADT, $2{,}407$ DriveTrack, and $106$ PStudio clips. 
By contrast, the published full-split results for SpatialTrackerV2, TAPIP3D, DELTA, and DELTAv2 are reported across all $4{,}569$ videos, with minival included.

\paragraph{TAPVid-3D protocols.}
\emph{Online} (\cref{tab:online_protocol}): each track is queried at its first visible frame $t_q$, predicted via a single forward pass, and evaluated solely on frames $t \ge t_q$. 
\emph{Standard} (\cref{tab:tapvid3d}): using the official benchmark queries, we run a forward pass $\hat X^{f}$ and a causal pass over the time-reversed clip $\hat X^{b}$, combining them as
\begin{equation*}
  \hat X_t = \begin{cases} \hat X^{f}_t & t \ge t_q \\ e^{c}\, \hat X^{b}_t & t < t_q \end{cases}, \qquad c = \operatorname{median}\bigl(\log \hat z^{f} - \log \hat z^{b}\bigr),
\end{equation*}
where $\hat z^{f}$ and $\hat z^{b}$ denote the predicted depths of each pass, and $c$ is a single clip-level log-scale offset computed over all points predicted in both passes.

\paragraph{Video depth.}
We follow the video depth evaluation protocol of MonST3R and CUT3R using CUT3R's official scoring code across four benchmarks: Sintel ($14$ sequences, final pass, all frames), KITTI ($13$ drives from the annotated validation split, camera 02, first $110$ frames), Bonn ($5$ sequences, frames $30$ to $139$, with RGB and depth images of crowd3 paired by index as in MonST3R), and TUM Dynamics ($8$ freiburg3 sequences, subsampled every third frame for the first $90$ frames). 
Each depth model processes each sequence causally; WASO runs Track-On-R on the deployed anchor grid without additional queries using ground-truth intrinsics, and applies its estimated log-scale $\hat S_t$ by multiplying the entire predicted depth map by $e^{-\hat S_t}$. 
For evaluation, each predicted depth sequence is aligned to ground truth via a single global scale and shift across all frames (solved via least absolute deviation in float64) with depth capped at $70$\,m. 
Finally, Abs Rel and $\delta < 1.25$ are averaged across sequences, weighted by the number of valid pixels per sequence.

\paragraph{Camera poses.}
The evaluated camera poses are WASO's frame-wise registrations obtained via PnP between the tracked anchors and the 3D map (using the frame-to-frame fallback when needed, and holding the previous pose if registration fails). 
ATE is computed as the RMSE of camera centers after aligning the predicted trajectory to ground truth (Sintel camera data and TUM ground-truth trajectories) via $\mathrm{Sim}(3)$ Umeyama alignment. 
RPE measures the RMSE of consecutive relative pose errors, reporting translation error in the $\mathrm{Sim}(3)$-aligned scale and rotation error in degrees. 
All metrics are averaged across sequences.

\paragraph{Runtime.}
\Cref{tab:ablation_waso} reports runtime measurements for the deployed pipeline evaluated frame by frame on a single NVIDIA A100 GPU under the online protocol. 
The 2D tracker, depth model, depth sampling, and WASO execute sequentially, with WASO running on a single CPU core. 
Throughput (FPS) is computed as the inverse of the mean per-frame runtime, including warm-up frames.

\section{Anchor grid size on ADT}
\label[supsection]{sec:supp_ablation}
In \cref{tab:ablation_waso}~(a), a denser anchor grid raises AJ on DriveTrack and PStudio but lowers it on ADT. 
\Cref{tab:supp_adt_split} splits ADT's AJ into static and moving queries. 
A query counts as moving if the criterion in \cref{sec:supp_impl} marks it moving in at least half of its visible frames ($22\%$ of ADT's queries), and each subset is scored using the clip's median scale factor computed across all queries, following the official metric. 
Static queries remain at $28$ AJ across grid sizes, so the entire drop occurs on moving queries ($9.6 \to 5.1$).

Moving queries drive their own higher AJ under a sparse grid. 
Removing ground-truth moving queries from the $2{\times}2$ map lowers their AJ from $9.5$ to $5.7$, matching the $32{\times}32$ grid ($5.1$), while static queries remain almost constant ($28.1 \to 28.9$). 
With few anchors, points on slowly moving hand-held objects pass the $1$\,px reprojection check: in the map, they are inliers in $43\%$ of their frames, close to the $57\%$ of static queries (\cref{tab:supp_adt_cull}), and account for $15.9\%$ of all inliers. 
As a result, the estimated pose and $\hat S_t$ partially follow them, and half of these anchors remain in the map. 
With a $32{\times}32$ grid, the static background pins down the pose: moving query points are inliers in only $16\%$ of their frames in the map, they make up $0.1\%$ of inliers, and $87\%$ of them are culled after the minimum of $4$ frames (\cref{tab:supp_adt_cull}).

A dense grid therefore locks $\hat S_t$ to the static scene, matching \cref{eq:scale}. 
Using the ground-truth frame scale on static points yields only $5.9$ AJ on moving queries, whereas a separate ground-truth scale for moving queries theoretically reaches $20.8$ AJ. 
Moving objects benefit from their own scale largely because they are much closer to the camera than the background scene and depth prediction error varies with distance. %

\begin{table}[h]
  \centering
  \footnotesize
  \setlength{\tabcolsep}{3pt}
  \begin{tabular}{@{}lcccc@{}}
    \toprule
    Grid & Anchors / clip & ADT & Static & Moving \\
    \midrule
    $2{\times}2$   & 41     & 29.0 & 28.1 & 9.5 \\
    $4{\times}4$   & 165    & 29.3 & 28.4 & 9.6 \\
    $8{\times}8$   & 667    & 28.0 & 27.9 & 8.2 \\
    $16{\times}16$ & 2{,}652  & 27.0 & 27.9 & 6.5 \\
    $32{\times}32$ & 10{,}609 & 26.1 & 27.9 & 5.1 \\
    \bottomrule
  \end{tabular}
  \caption{\textbf{Anchor grid size on ADT, static vs moving queries.} AJ (\%) on TAPVid-3D minival ADT, online protocol, Track-On-R + MoGe-3 with WASO, no depth filtering; cell-centred $n{\times}n$ grids as in \cref{tab:ablation_waso}~(a) (the $8{\times}8$ row is the cell-centred grid, not the deployed layout). Static / moving: AJ of the queries the ground truth labels static / moving in at least half of their visible frames, scored with the clip's median scale factor of all queries.}
  \label{tab:supp_adt_split}
\end{table}

\begin{table}[h]
  \centering
  \footnotesize
  \setlength{\tabcolsep}{3pt}
  \begin{tabular}{@{}llccc@{}}
    \toprule
    Grid & Queries & Culled & Frames to cull & Inlier rate \\
    \midrule
    $2{\times}2$   & moving & $51\,\%$ & $13$ & $43\,\%$ \\
                   & static & $33\,\%$ & $5$  & $57\,\%$ \\
    $8{\times}8$   & moving & $54\,\%$ & $9$  & $42\,\%$ \\
                   & static & $34\,\%$ & $5$  & $58\,\%$ \\
    $32{\times}32$ & moving & $87\,\%$ & $4$  & $16\,\%$ \\
                   & static & $32\,\%$ & $5$  & $58\,\%$ \\
    \bottomrule
  \end{tabular}
  \caption{\textbf{Culling of moving and static query points on ADT.} Online protocol, Track-On-R + MoGe-3 with WASO, cell-centred grids as in \cref{tab:supp_adt_split}. Culled: share of the query points that entered WASO's map and were later culled; frames to cull: median number of frames in the map of the culled points ($4$ is the minimum of the culling rule); inlier rate: share of a point's frames in the map in which it is a RANSAC inlier.}
  \label{tab:supp_adt_cull}
\end{table}

\section{Camera poses}
\label[supsection]{sec:supp_poses}
TUM dyn.$^-$ in \cref{tab:poses} excludes the three walking\_xyz, walking\_halfsphere, and walking\_rpy sequences, where moving people carry a large fraction of the anchors during camera motion, while retaining sitting\_static, sitting\_xyz, sitting\_halfsphere, sitting\_rpy, and walking\_static.

\section{Qualitative results}
\begin{figure*}[t]
  \centering
  \includegraphics[width=0.85\linewidth]{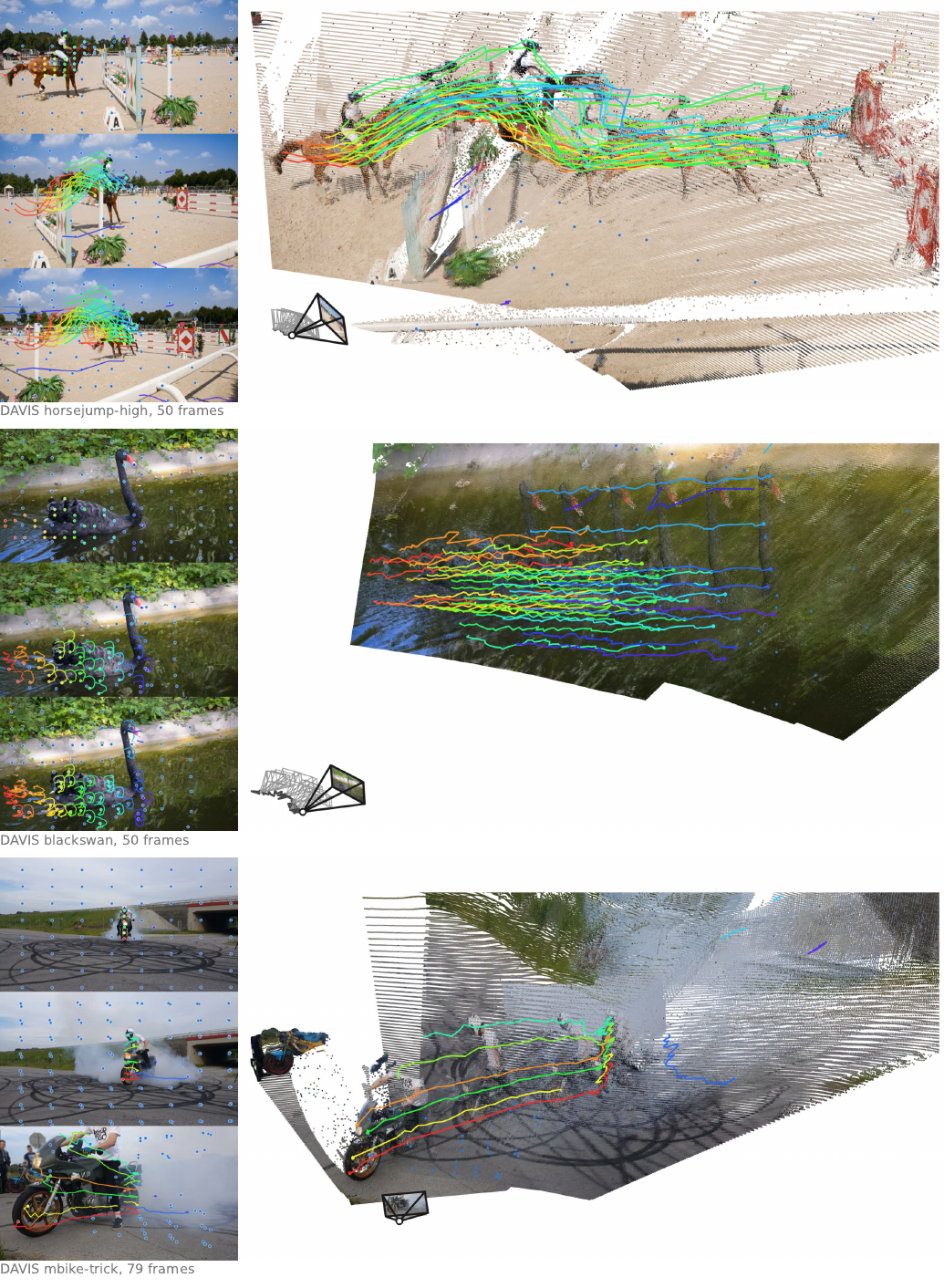}
  \caption{\textbf{WASO in 3D on DAVIS.} 
  Left: first, middle, and last input frames. 
  Right: WASO's 3D world at the final frame, fused from six evenly spaced frames rather than all frames. 
  Colored trajectories show moving query points (2D tracks in the input frames and 3D trails in the world, one color per point), defined as points displaced by more than $15\%$ of their depth in WASO's world and rejected by WASO's RANSAC in most frames. 
  Blue marks WASO's anchors in both the 2D frames and 3D world; grey and black denote WASO's past and current cameras. 
  Static query points are omitted.}
  \label{fig:supp_showcase}
\end{figure*}

\begin{figure*}[p]
  \centering
  \includegraphics[width=0.85\linewidth]{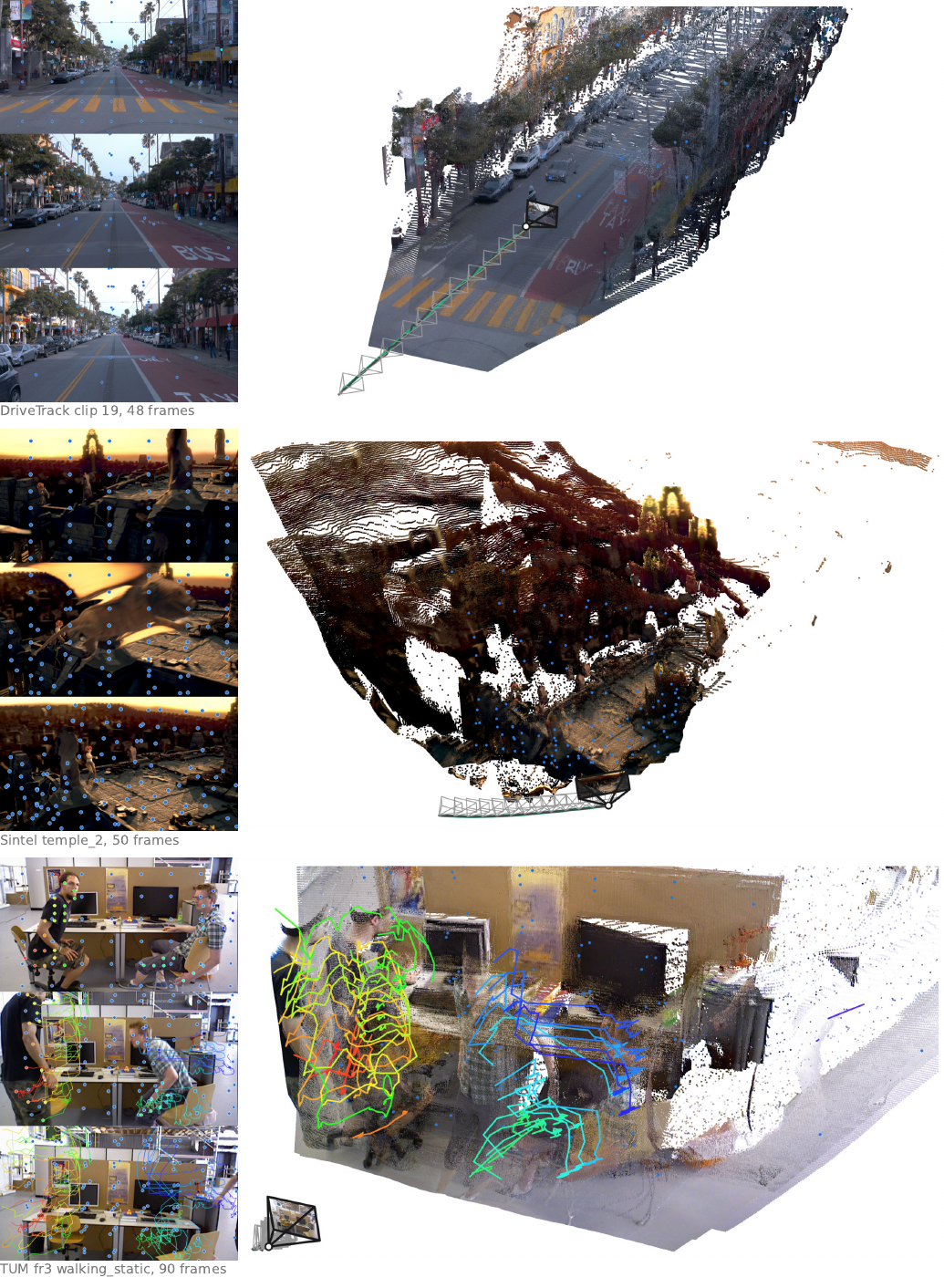}
  \caption{\textbf{WASO in 3D with ground-truth poses.} As \cref{fig:supp_showcase}, on DriveTrack (TAPVid-3D minival; moving by the ground-truth label), Sintel and TUM; green: the ground-truth camera path, aligned to WASO's with one $\mathrm{Sim}(3)$ over the clip. DriveTrack clip 19 has no moving query points (its tracked car is parked); Sintel is shown without trails, as there the points WASO rejects are depth noise on static structure.}
  \label{fig:supp_showcase_gt}
\end{figure*}

\label[supsection]{sec:supp_qual}
We evaluate the deployed online pipeline (Track-On-R and MoGe-3 with WASO run causally frame by frame) on sequences both with and without 3D ground truth: TAPVid-3D minival under the online protocol (using ground-truth queries and intrinsics), the video-depth and pose sequences Sintel temple\_2 and TUM walking\_static (using a $24{\times}24$ query grid initialized at frame $0$ and ground-truth intrinsics), and DAVIS~\cite{doersch_tap-vid_2023}, which lacks 3D ground truth (using the same grid and the focal length estimated by MoGe-3 on frame $0$). 
\Cref{fig:supp_showcase,fig:supp_showcase_gt} visualize WASO's 3D world reconstruction, with \cref{fig:supp_showcase_gt} also showing the ground-truth camera trajectory. %

\begin{figure*}[t]
  \centering
  \includegraphics[width=\linewidth]{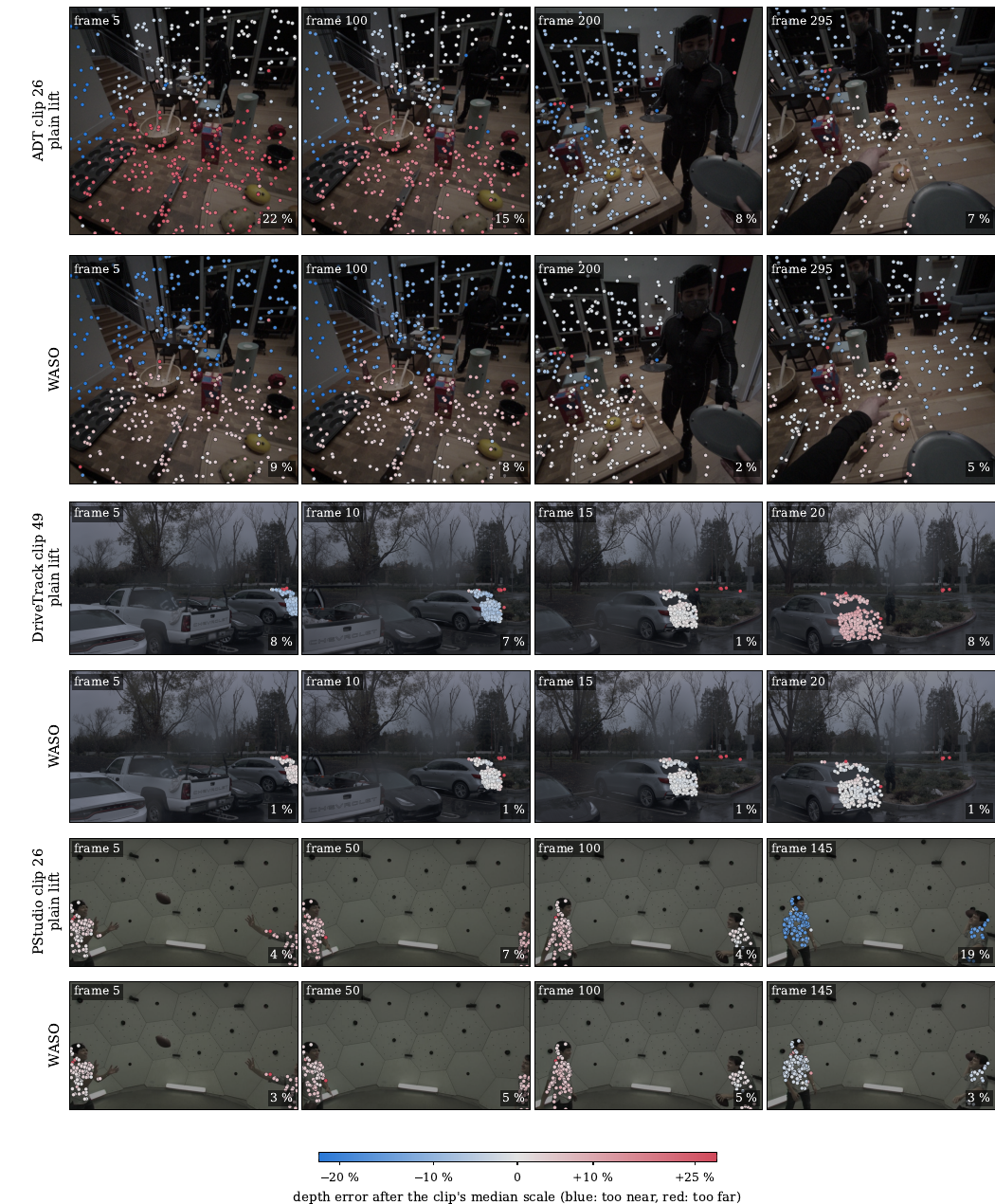}
  \caption{\textbf{Depth error per point over time.} Every visible query at its tracked position, coloured by its depth error against the ground truth after the clip's median scale factor (as in the metric), for plain lifting and WASO; number: the frame's median absolute depth error.}
  \label{fig:supp_error}
\end{figure*}

\Cref{fig:supp_error} compares predicted point depths against ground truth: plain lifting suffers whole-frame drift toward or away from the camera (on PStudio clip $26$, frame $145$: $19\%$ median error versus $3\%$ with WASO; on ADT clip $26$, frame $5$: $22\%$ versus $9\%$).

\begin{figure*}[t]
  \centering
  \includegraphics[width=\linewidth]{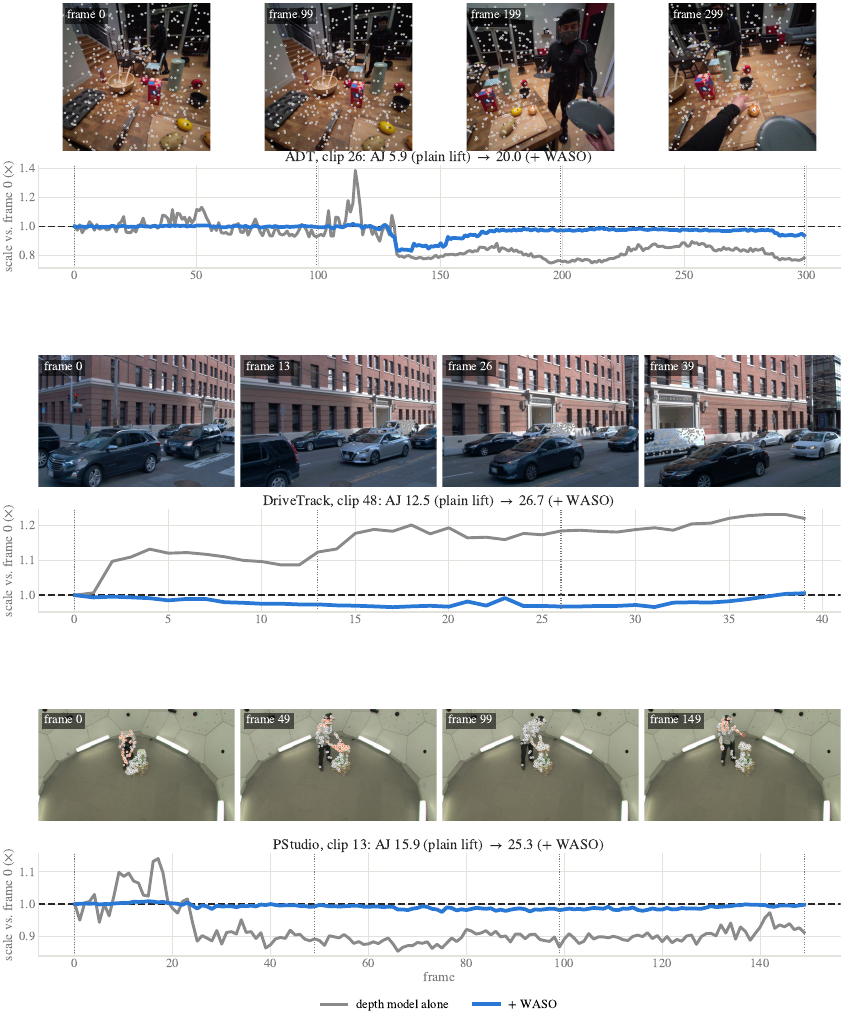}
  \caption{\textbf{Per-frame scale.} One clip per TAPVid-3D subset where WASO steadies the static scene's scale most. Curves: the depth model's frame scale on static points (\cref{eq:scale}) relative to frame $0$, alone (grey) and after WASO (blue); $1\times$ (dashed) is a constant scale. Frames: the query points, orange where they move at that frame and grey where they are static (ground truth). Titles: AJ (\%) of the clip, plain lift and + WASO.}
  \label{fig:supp_scale}
\end{figure*}

\begin{figure*}[t]
  \centering
  \includegraphics[width=\linewidth]{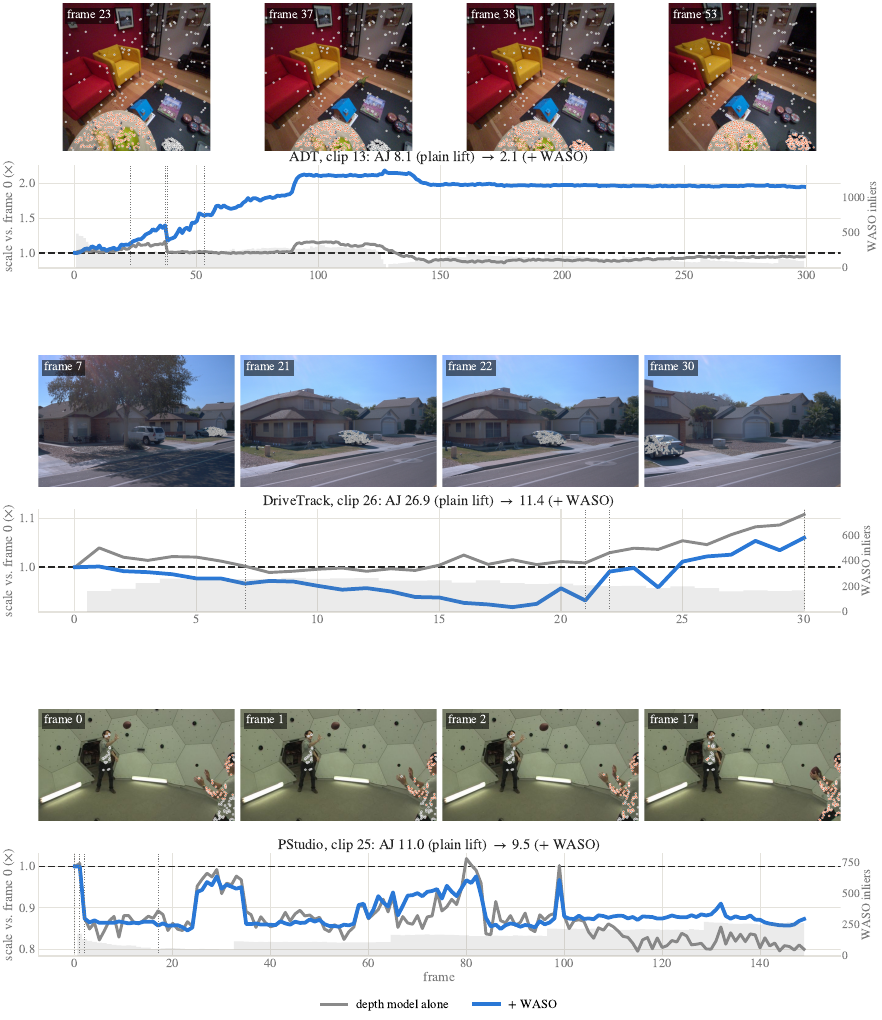}
  \caption{\textbf{Failure cases.} One clip per TAPVid-3D subset where WASO lowers AJ most. Curves and query points as in \cref{fig:supp_scale}, grey area at the bottom: WASO's inliers per frame; frames around WASO's largest wrong step.}
  \label{fig:supp_fail}
\end{figure*}

\Cref{fig:supp_scale,fig:supp_fail} show one clip per TAPVid-3D subset selected from clips that contain static points in every frame: \cref{fig:supp_scale} shows the clip where WASO best stabilizes static-scene scale (among clips gaining at least $2$ AJ points), while \cref{fig:supp_fail} shows the clip where WASO decreases AJ the most. 
These three failure cases stem from distinct causes. 
In ADT clip $13$, WASO's inliers lock onto a moving object for an extended period, causing $\hat S_t$ to track it: the wearer carries a plate of fruit close to the camera with roughly half of the queries on it. 
Moving rigidly with the camera, the plate forms the largest rigid consensus and dominates the inliers until frame $90$, driving the static scene's corrected scale to $2\times$ and leaving that biased scale in the map even after the plate is set down. 
In DriveTrack clip $26$, the scene is static and the raw depth scale stays steady, whereas WASO's corrected scale dips by roughly $5\%$ over several frames; although small, this offset more than halves AJ because DriveTrack's evaluation thresholds are very tight relative to scene depth. 
In PStudio clip $25$, WASO registers almost exclusively on the static dome and matches the raw depth model's static-scene accuracy; the AJ drop comes from the moving people, whose depth error is a local foreground bias rather than a global per-frame scale offset and is therefore not corrected by a frame-level scale adjustment.

\end{document}